\documentclass[10pt,twocolumn,letterpaper]{article}
\usepackage[pagenumbers]{evopaper}
\usepackage{colortbl,tabularx}
\definecolor{linkblue}{rgb}{0.21,0.49,0.74}
\usepackage[pagebackref,breaklinks,colorlinks,allcolors=linkblue]{hyperref}
\hypersetup{
  pdftitle={EvoVAD: Data-Centric Recursive Self-Improvement for Video Anomaly Detection},
  pdfauthor={Zihao Liu, Yulin Li, Li Jiang, Jian Zhao, Zhuotao Tian}
}

\title{\vspace*{-19pt}EvoVAD: Data-Centric Recursive Self-Improvement\\for Video Anomaly Detection\vspace{-12pt}}
\author{
  Zihao Liu$^{1,2}$ \quad Yulin Li$^{1}$ \quad Li Jiang$^{3}$ \quad Jian Zhao$^{2}$ \quad Zhuotao Tian$^{4}$ \\[2pt]
  \normalsize $^{1}$Harbin Institute of Technology \quad $^{2}$Beijing Zhongguancun Academy \\
  \normalsize $^{3}$The Chinese University of Hong Kong Shenzhen \quad $^{4}$Shenzhen Loop Area Institute
}

\begin{document}
\maketitle

\suppressfloats[t]
\begin{figure}[t]
  \centering
  \includegraphics[width=\columnwidth]{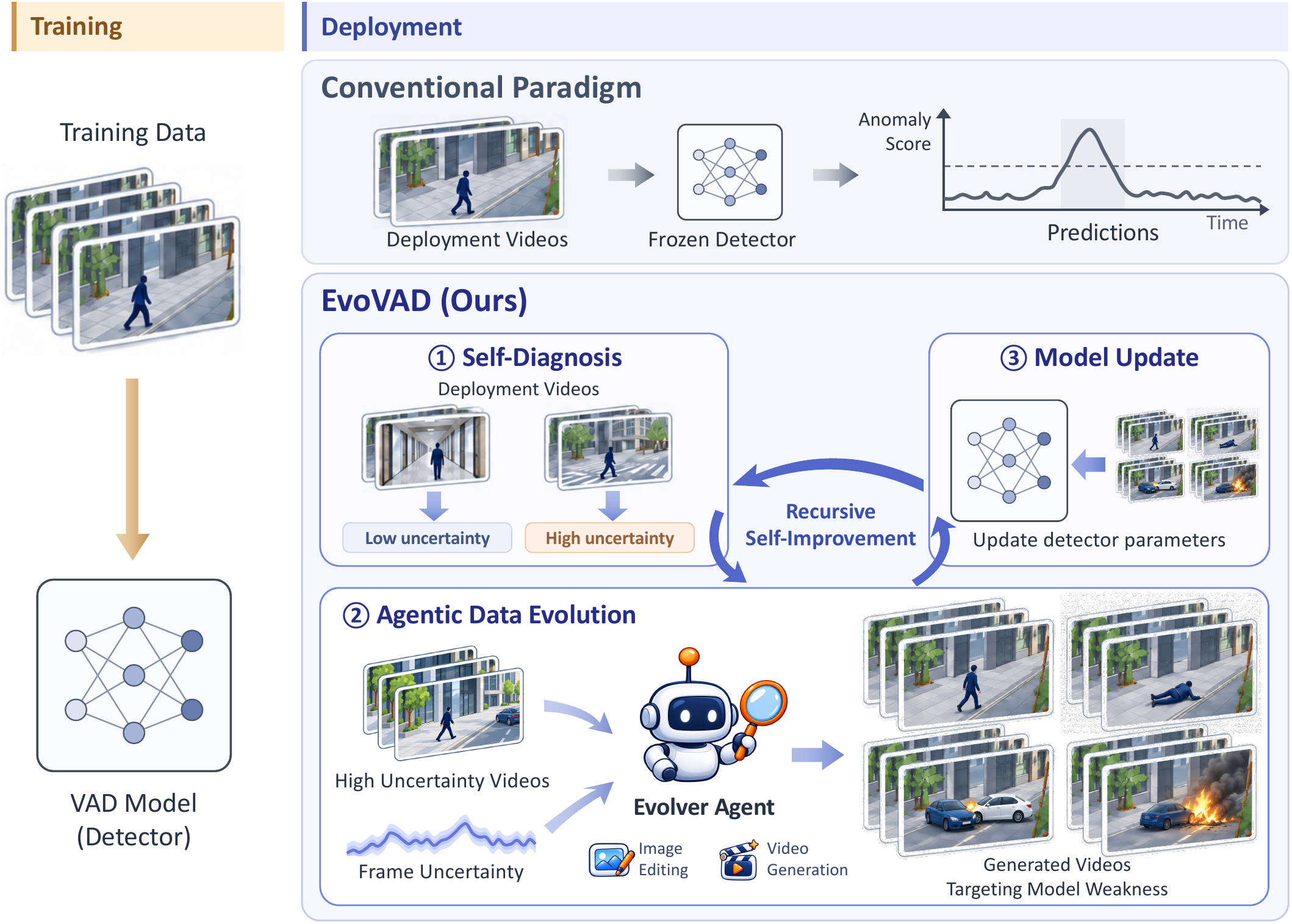}
  \caption{\textbf{EvoVAD enables in-deployment recursive self-improvement.}
  Unlike conventional static deployment (top), EvoVAD operates an autonomous closed loop during deployment (bottom).
  The Evolver Agent analyzes uncertain videos to synthesize targeted normal and anomalous samples in the same scene, iteratively updating the detector.}
  \label{fig:teaser}
  \vspace{-1em}
\end{figure}

\begin{abstract}
Real-world Video Anomaly Detection (VAD) requires detectors to adapt to dynamic environments, yet conventional models remain static during deployment.
While recursive self-improvement (RSI) offers a promising solution, existing attempts face critical limitations:
1) relying on ground-truth supervision that is unavailable during deployment;
2) optimizing textual prompts, which is ineffective or impossible for lightweight detectors that remain irreplaceable in VAD; and
3) optimizing solely within training datasets, failing to adapt to unseen scenes.
To overcome these limitations, we propose the first model-agnostic, data-centric RSI framework for VAD, EvoVAD, which shifts the optimizing target from prompts or memories to data.
Guided by training-free uncertainty estimation, the proposed framework selects videos with high prediction uncertainty during deployment, and an Evolver Agent analyzes the scene and frame-level uncertainty to diagnose potential causes of misjudgment and synthesizes videos with different activities in the same scene. The synthesized videos form a dedicated dataset targeting the model’s weaknesses, which is used to fine-tune the detector and initiate the next round of self-improvement.
Extensive experiments on four mainstream VAD architectures across cross-domain, open-vocabulary, and open-world paradigms demonstrate that EvoVAD consistently achieves substantial performance gains.
Code and models will be released to the public.
\end{abstract}

\section{Introduction}

Video Anomaly Detection (VAD) aims to identify frames that deviate from expected patterns in videos.
In practice, real-world deployment requires detectors to adapt to dynamic environments with unseen activities.
However, as illustrated in Fig.~\ref{fig:teaser}, conventional methods follow a rigid, static paradigm: once trained, detectors remain frozen during deployment, lacking in-deployment self-improvement to new scenes.
A promising yet underexplored path toward bridging this gap lies in recursive self-improvement (RSI), which empowers detectors to autonomously diagnose their bottlenecks and bootstrap capabilities in a closed loop.

Recent advances have demonstrated the strong potential of RSI in general video understanding~\cite{huang2026meta,luo2026videorsi}, yet it remains largely unexplored in VAD.
Recently, several studies have introduced similar self-refinement ideas~\cite{ye2025vera,erregue2026prismvau,leng2026lrpo,feng2021mist,shi2024arms,yang2026adplg}.
Specifically, one line of research adopts a gradient-free paradigm by iteratively optimizing textual prompts for multimodal large language models (MLLMs)~\cite{ye2025vera,erregue2026prismvau,leng2026lrpo}.
While MLLMs offer superior reasoning and interpretability, lightweight models of diverse architectures remain irreplaceable in VAD for edge deployment, where prompt optimization is often inapplicable. Moreover, their prompt optimization relies on ground-truth supervision, which is inherently unavailable during deployment.
Conversely, another line of works employs self-training strategies by iteratively refining pseudo-labels~\cite{feng2021mist,shi2024arms,yang2026adplg}.
However, by only updating labels on a fixed training set, these methods cannot overcome the model's intrinsic weaknesses on unseen activities, and similarly fail to evolve during deployment.
Therefore, a key question arises: \textit{how can we empower arbitrary models to recursively self-improve during deployment in a supervision-free closed loop?}

Answering this question requires resolving two core challenges: \textit{what to evolve} and \textit{how to effectively evaluate model predictions without ground-truth during evolving to guide subsequent iterations}.
\textbf{First}, given the inherent scarcity of VAD data and the fact that higher-quality data consistently yields better performance, a natural solution is to drive the evolution from a data-centric perspective.
Although recent works have explored synthetic data for detector training and benchmarking~\cite{hashimoto2026pavad,li2026pistachio,wu2024ovvad,narwade2025synthetic}, these offline approaches do not close the loop between potential model failures during deployment and targeted data synthesis for continual model improvement.
This motivates us to propose a targeted data evolution strategy that selectively synthesizes samples tailored to the deployment scenarios where the model underperforms.
\textbf{Second}, in the absence of ground-truths during deployment, identifying such potential failures requires relying on intrinsic signals of prediction uncertainty.
Existing studies estimate uncertainty through Evidential Deep Learning (EDL)~\cite{huang2025mel,zhu2022openset} or multi-model consistency~\cite{jain2024cdl}.
However, these approaches require evidential classifiers or multiple predictors, complicating their use as a general uncertainty estimator across arbitrary trained detectors.
Therefore, we introduce a minimalist, model-agnostic uncertainty estimation strategy based on the prediction variance under input data perturbations.

Driven by these insights, we introduce \textbf{EvoVAD}, a plug-and-play recursive framework that empowers arbitrary VAD models to improve via a data-centric loop during deployment.
As illustrated in Fig.~\ref{fig:teaser}, EvoVAD establishes an in-deployment closed loop comprising self-diagnosis, agentic data evolution, and model update. Specifically, the detector first identifies videos during deployment with high prediction uncertainty via input perturbations (e.g., cropping, masking). Then, during \textit{Agentic Data Evolution}, an \textit{Evolver Agent} equipped with image editing and video generation tools analyzes the scene context and model predictions of uncertain videos to diagnose the sources of uncertainty, and synthesizes targeted videos prone to confusion in that scene, covering both normal behaviors and diverse anomalies (e.g., fall, crash, and explosion). Finally, the model is fine-tuned on the synthesized data to improve its decision boundaries.

Extensive experiments show that EvoVAD consistently improves performance across three VAD paradigms (cross-domain, open-vocabulary, and open-world) and four VAD architectures. In just two rounds of self-improvement, EvoVAD achieves approximately 80\% of its total gain over the baseline, with continued optimization enabling further improvements.
Our contributions are summarized as follows:

\begin{itemize}
    \item We propose EvoVAD, the first model-agnostic, data-centric recursive self-improvement framework for VAD, empowering arbitrary detectors to self-improve in a closed loop without ground-truth during deployment.
    \item We introduce the Agentic Data Evolution process driven by an Evolver Agent, which diagnoses model weaknesses via prediction uncertainty and scene analysis, and synthesizes targeted samples to address these weaknesses.
    \item Experiments across cross-domain, open-vocabulary, and open-world benchmarks demonstrate that EvoVAD consistently improves arbitrary detectors during deployment.
\end{itemize}

\begin{figure*}[!t]
    \centering
    \captionsetup{skip=1pt}
    \includegraphics[width=0.9\textwidth]{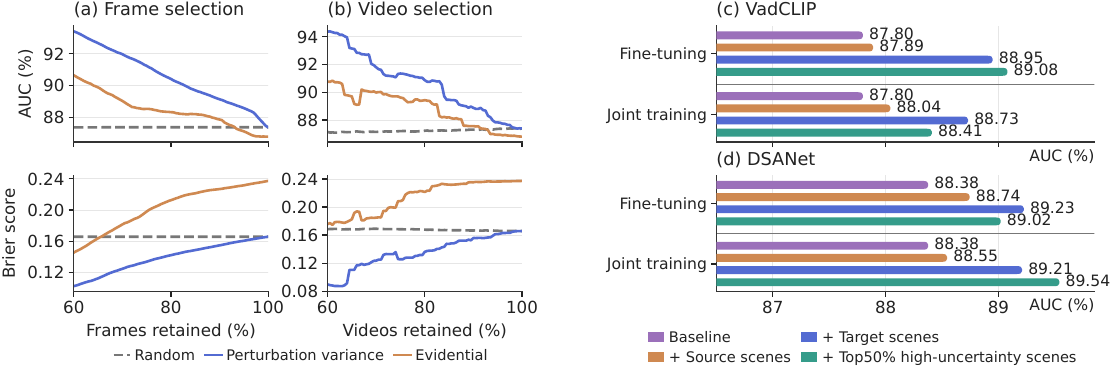}
    \caption{\textbf{Exploratory experiments of uncertainty estimation~(a--b) and deployment-scene adaptation~(c--d).}
    (a--b)~We evaluate VadCLIP on UCF-Crime by progressively removing videos selected by different uncertainty methods. Perturbation variance identifies unreliable predictions at both frame and video levels.
    (c--d)~We train or fine-tune VadCLIP and DSANet on the re-partitioned MSAD using different additional data. Deployment-scene data yields greater gains than additional source-scene data, while its high-uncertainty half achieves comparable or better performance than the full set.
    }
    \label{fig:motivation}
\end{figure*}

\section{Related Work}

\paragraph{Recursive Self-Improvement Systems.}
Recursive self-improvement enables systems to iteratively improve their own performance using feedback from prior executions~\cite{duan2026last}, spanning prompt optimization~\cite{guo2024evoprompt}, harness evolution~\cite{zhang2025dgm}, and architecture optimization~\cite{xu2026asievolve}.
In video understanding, META~\cite{huang2026meta} extracts reusable macro-tools and failure priors from tool trajectories, while Video-RSI~\cite{luo2026videorsi} evolves executable harnesses offline from training-video failures.
However, this approach remains underexplored in VAD, where existing improvement strategies primarily focus on training-stage refinement, including active frame selection~\cite{divya2025dynamic}, verbalized machine learning ~\cite{ye2025vera} and distillation of rewarded reasoning trajectories~\cite{leng2026lrpo}.
EvoVAD instead establishes a data-centric RSI loop during deployment, using detector uncertainty to guide supervision without human annotation.

\paragraph{Deployment Adaptation.}
Deployment adaptation uses unlabeled deployment data to update a trained model without source data~\cite{wang2021tent}.
TENT~\cite{wang2021tent} minimizes prediction entropy by estimating normalization statistics and optimizing affine parameters.
SAR~\cite{niu2023sar} filters unreliable samples and applies sharpness-aware entropy minimization to stabilize updates.
ViTTA~\cite{lin2023vitta} aligns video feature statistics with stored training statistics and enforces consistency across augmented views.
However, these methods are limited to the use of intrinsic signals and introduce no additional knowledge for unseen scenes.
EvoVAD instead employs an MLLM-based Evolver Agent with multiple tools to analyse uncertain scenes and activities, and synthesize targeted data to adapt the detector through fine-tuning.

\paragraph{Generative Models in Video Anomaly Detection.}
Generative models alleviate anomaly scarcity through synthetic data and augmentation.
\cite{hashimoto2026pavad} synthesizes training videos via CLIP-guided image selection and VLM-refined prompts.
\cite{li2026pistachio} builds large-scale synthetic VAD benchmarks through designed pipeline.
\cite{wu2024ovvad} inserts synthesized anomaly clips into normal videos.
\cite{narwade2025synthetic} edits videos via generating new objects.
However, these methods generate data offline and cannot target the detector's current weaknesses for specific deployment scenes.
EvoVAD instead embeds generation in a recursive deployment loop, where the Evolver Agent synthesizes contrasting normal and abnormal videos targeting the scenes that the detector struggles to classify.

\section{Background and Motivation}

\subsection{Task Definition}

We first formally define the task paradigm of Recursive Self-Improvement for VAD. In standard VAD, a detector $f$ takes a video $x=(v_t)_{t=1}^{T}$ with $T$ frames as input and performs binary classification for each frame, predicting frame-level anomaly scores $f(x)=(s_t)_{t=1}^{T}\in[0,1]^T$, where $s_t$ represents the estimated probability that frame $v_t$ is anomalous.
Given an already trained detector $f_0$ and $N$ unlabeled videos $\mathcal{X}=(x_i)_{i=1}^N$ during deployment, an in-deployment self-improvement procedure $\mathcal{A}$ recursively adapts the detector without modifying the training pipeline, accessing source data, or requiring deployment annotations.

Specifically, $\mathcal{A}$ recursively improves the detector through $K$ rounds of self-diagnosis, evolution, and model update:
\begin{equation}
\label{eq:recursive_adaptation}
\left\{\begin{aligned}
    \text{\small Self-diagnosis:}&\quad
    q_k = \mathcal{Q}(f_k,\mathcal{X}), \\
    \text{\small Evolution:}&\quad
    z_{k+1} = \mathcal{E}(z_k,f_k,q_k), \\
    \text{\small Model update:}&\quad
    f_{k+1} = \mathcal{U}(f_k,z_{k+1}).
\end{aligned}\right.
\end{equation}
Here, $k \in \{0, \dots, K-1\}$ denotes the adaptation round. In each round, the diagnostic operator $\mathcal{Q}$ evaluates the detector $f_k$ on videos $\mathcal{X}$ during deployment to extract a diagnostic signal $q_k$, which exposes model weaknesses.
Then, according to $q_k$, the evolutionary operator $\mathcal{E}$ improves the evolving target $z_{k+1}$, which is used to update the detector to $f_{k+1}$ in the subsequent model update step $\mathcal{U}$.
The evolving target $z$ could be instantiated as prompts, network architectures, memory banks, or data.
The overall objective is to obtain a self-improvement procedure that maximizes the detection performance of the adapted detector:
\begin{equation}
    \mathcal{A}^\star = \arg\max_{\mathcal{A}} \mathcal{R}\big([\mathcal{A}(f_0,\mathcal{X})](\mathcal{X}), \mathcal{Y}\big),
\end{equation}
where $\mathcal{Y}=(y_i)_{i=1}^N$ denotes ground-truth and $\mathcal{R}$ measures detection performance.

\subsection{Key Observations}

According to the task definition, realizing in-deployment RSI centers on designing the three operators: $\mathcal{Q}$, $\mathcal{E}$, and $\mathcal{U}$.
Specifically, the instantiations of $\mathcal{E}$ and $\mathcal{U}$ are governed by the choice of the evolving target $z$.
While existing paradigms often designate $z$ as prompts or memory banks, such choices, however, are constrained to specific network architectures (e.g., LLM).
To establish a model-agnostic framework, we formulate a data-centric paradigm by selecting data as the evolving target $z$.
Accordingly, we conduct two exploratory experiments to investigate the diagnostic method ($\mathcal{Q}$) and the evolutionary target ($z$).

\begin{figure*}[t]
  \centering
  \includegraphics[width=\textwidth]{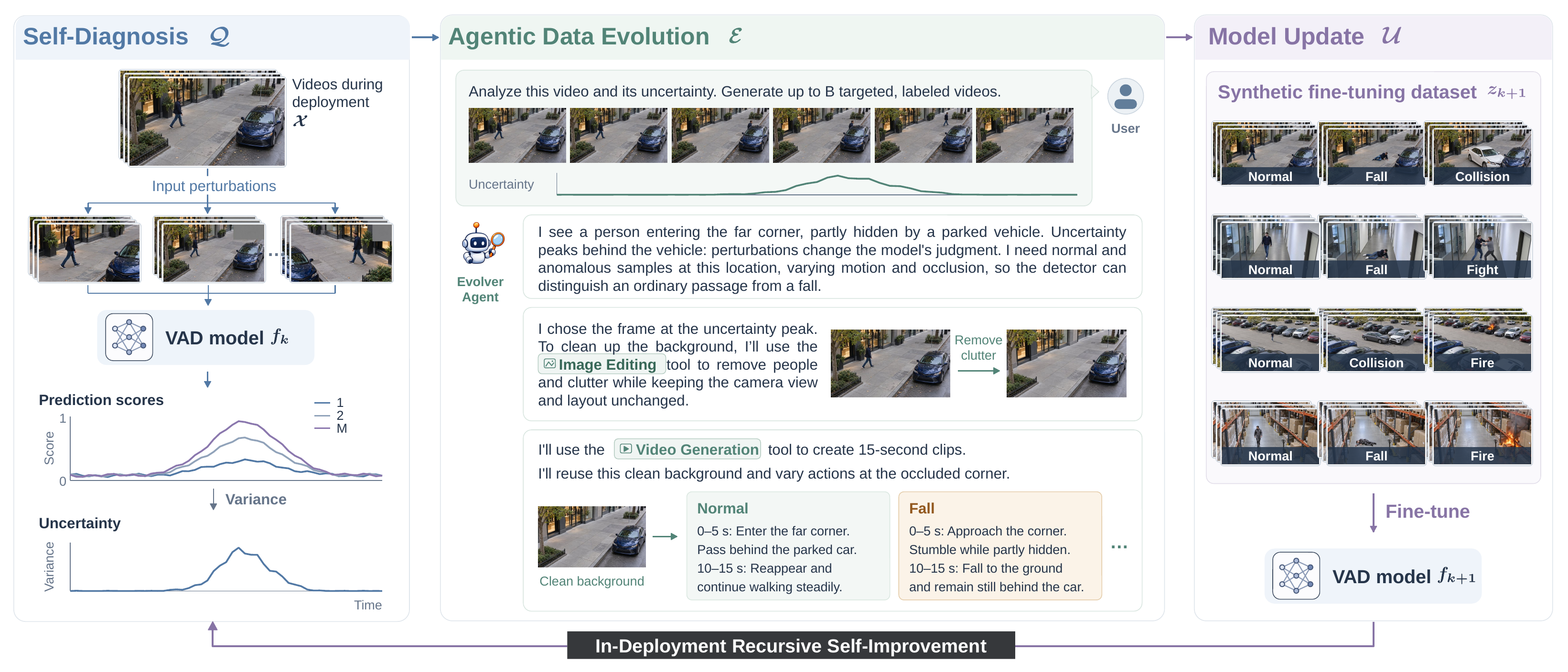}
  \caption{\textbf{Overview of the EvoVAD framework.}
  EvoVAD establishes an autonomous in-deployment closed loop of three stages:
  (1)~\textbf{Self-Diagnosis}: The detector evaluates unlabeled videos under input perturbations, computing prediction variances as uncertainty estimates to expose model weaknesses.
  (2)~\textbf{Agentic Data Evolution}: The Evolver Agent inspects uncertain videos and synthesizes targeted normal and anomalous videos for the deployment scene.
  (3)~\textbf{Model Update}: The detector is fine-tuned on the synthesized data with its original training objective for the next recursive round.}
  \label{fig:framework}
  \vspace{-1em}
\end{figure*}

\noindent\textbf{Observation 1: Intrinsic prediction uncertainty identifies model weaknesses without modifying the training process.}
Since ground-truths are unavailable during deployment, the diagnostic operator $\mathcal{Q}$ requires an intrinsic signal to locate model weaknesses.
To investigate this, we employ VadCLIP~\cite{wu2024vadclip} on UCF-Crime~\cite{sultani2018ucfcrime} to compare perturbation variance (measuring prediction variance under input feature perturbations), evidential uncertainty (using an EDL~\cite{sensoy2018edl} head that requires retraining), and random selection.
Ranking samples by frame- and video-level uncertainty, we progressively remove the most uncertain samples.
As shown in Figure~\ref{fig:motivation}(a--b), removing uncertain samples steadily improves AUC and reduces Brier score, confirming that both approaches effectively locate samples that degrade performance.
However, EDL conflicts with our task definition by requiring model retraining, which also incurs an initial performance drop.
In contrast, \textit{perturbation variance exposes weaknesses in a training-free manner, serving as an ideal diagnostic operator $\mathcal{Q}$ during deployment.}

\noindent\textbf{Observation 2: Adapting detectors on deployment-scene videos brings substantial performance gains.}
Since data serves as a model-agnostic evolutionary target $z$, we explore what kind of data most effectively enhances detection performance.
Therefore, we conduct experiments on MSAD~\cite{zhu2024msad} by leveraging its scene annotations to re-partition the dataset into source scenes and target scenes.
Specifically, we first train VadCLIP and DSANet~\cite{yin2026dsanet} on source-scene videos, and then adapt them via fine-tuning or joint training using equal amounts of additional source-scene and target-scene data.

As shown in Figure~\ref{fig:motivation}(c--d), incorporating target-scene videos yields substantially greater performance gains on test sets across both detectors than expanding source-scene data.
We further rank target-scene videos by perturbation variance and adapt the detectors using only the 50\% with the highest uncertainty. This subset achieves comparable or even higher performance than using all target-scene videos, suggesting that the \textit{performance gains largely stem from addressing the detectors' weaknesses}.
These findings motivate synthesizing data tailored to challenging scenes.

\noindent\textbf{Methodological Motivation.}
The above observations demonstrate that without accessing source data or modifying model architectures, detectors can reliably identify their own weaknesses, and targeted adaptation on deployment scenes significantly boosts performance.
These findings support our proposal that detectors may be able to achieve autonomous in-deployment self-improvement through a data-centric closed loop, utilizing intrinsic uncertainty to locate unreliable samples and synthesizing targeted deployment-scene data to drive continual model updates.

\section{Method}
\label{sec:method}

Motivated by our exploratory findings, we propose EvoVAD to realize in-deployment RSI through self-diagnosis (\cref{subsec:diagnosis}), agentic data evolution (\cref{subsec:evolution}), and model update (\cref{subsec:update}). We first introduce the overall framework in \cref{subsec:overview}, and then describe each stage in detail.

\subsection{Framework Overview}
\label{subsec:overview}

EvoVAD realizes the recursive self-improvement formulation in Eq.~\eqref{eq:recursive_adaptation} by anchoring the evolving target to a data-centric paradigm during deployment.
As illustrated in Figure~\ref{fig:framework}, starting from a pre-trained detector $f_0$ and unlabeled videos during deployment, EvoVAD executes multiple recursive rounds without human intervention.

Specifically, in each round, the workflow proceeds through three collaborative stages:
first, the detector undergoes self-diagnosis ($\mathcal{Q}$) by evaluating prediction uncertainty under input perturbations, exposing unreliable videos during deployment via diagnostic signals;
next, an autonomous Evolver Agent conducts agentic data evolution ($\mathcal{E}$) to inspect uncertain deployment scenes, recovering clean backgrounds and synthesizing scene-consistent normal and anomalous videos as targeted adaptation data;
finally, model update ($\mathcal{U}$) fine-tunes the detector on this synthesized data with its original training objective, producing an adapted model with sharpened decision boundaries.
By evolving data rather than altering model architectures or prompts, EvoVAD maintains strict model-agnostic flexibility across diverse detectors.

\subsection{Self-Diagnosis}
\label{subsec:diagnosis}

Motivated by the observation that perturbation variance identifies unreliable samples, we introduce an input perturbation mechanism to diagnose model weaknesses during deployment.
For each video $x_i \in \mathcal{X}$ during deployment, we generate $M$ input variants by applying simple perturbations:
(1) spatial random cropping,
(2) random frame feature dropout, and
(3) random frame shuffling.
We find that basic perturbation types are sufficient in the experiments.

Feeding these $M$ variants into the current detector $f_k$ yields $M$ prediction sequences $\big(\hat{s}_{i,t}^{(m)}\big)_{t=1}^T$ for $m \in \{1, \dots, M\}$.
We quantify the frame-level uncertainty $u_{i,t}$ as the sample standard deviation across the $M$ predictions:
\begin{equation}
\label{eq:frame_std}
u_{i,t} = \sqrt{\frac{1}{M-1}\sum_{m=1}^M \big(\hat{s}_{i,t}^{(m)} - \bar{s}_{i,t}\big)^2}, \, \bar{s}_{i,t} = \frac{1}{M}\sum_{m=1}^M \hat{s}_{i,t}^{(m)}.
\end{equation}

To identify unreliable videos during deployment, we compute the video-level uncertainty $U(x_i)$ as the average over the top-$H$ most uncertain frames:
\begin{equation}
\label{eq:video_uncertainty}
U(x_i) = \frac{1}{H}\sum_{t \in \operatorname{Top}_H(\mathbf{u}_i)} u_{i,t},
\end{equation}
where $\mathbf{u}_i = (u_{i,t})_{t=1}^T$ denotes the frame-level uncertainty trajectory, and $\operatorname{Top}_H(\mathbf{u}_i)$ selects the frame indices with the $H$ largest uncertainty values.
Finally, all videos during deployment are ranked in descending order of $U(x_i)$, and the subset with the highest uncertainty, denoted as $\mathcal{X}_k^{\text{unc}} \subset \mathcal{X}$, is selected for the subsequent evolutionary stage.

\subsection{Agentic Data Evolution}
\label{subsec:evolution}

Given the uncertain videos $\mathcal{X}_k^{\text{unc}}$ during deployment, the next step is to generate scene-tailored adaptation data to resolve model weaknesses.
Our exploratory findings show that adapting detectors on the specific deployment scenes where they hesitate is far more effective than accumulating generic data.
We therefore introduce the \textit{Evolver Agent} $\pi_{\text{agent}}$, an autonomous MLLM-powered agent that investigates each uncertain video $x_i \in \mathcal{X}_k^{\text{unc}}$ during deployment to synthesize scene-tailored adaptation data without ground-truth annotations.

For each uncertain video $x_i$ during deployment, the Evolver Agent is provided with five components:
(1) a visual uncertainty curve image $\mathcal{I}_i^{\text{unc}}$ rendering the frame-level uncertainty trajectory $\mathbf{u}_i$;
(2) a sequence of keyframes $\mathcal{V}_i = \{v_{i, l}\}_{l=1}^L$ uniformly sampled from the video during deployment;
(3) an image editing tool $\mathcal{G}_{\text{img}}$ capable of foreground removal and background inpainting;
(4) a video generation tool $\mathcal{G}_{\text{vid}}$ capable of synthesizing videos from an initial reference frame and a text prompt; and
(5) a generation budget $B$ specifying the number of videos to synthesize for this scene.
The output of this process is a synthesized dataset $\mathcal{D}_i^{\text{syn}}$ containing scene-tailored labeled videos:
\begin{equation}
\label{eq:agent_interface}
\mathcal{D}_i^{\text{syn}} = \pi_{\text{agent}}\big(\mathcal{I}_i^{\text{unc}},\, \mathcal{V}_i,\, \mathcal{G}_{\text{img}},\, \mathcal{G}_{\text{vid}},\, B\big).
\end{equation}

Conditioned on these inputs, the agent first diagnoses the detector's weaknesses by correlating the visual uncertainty curve $\mathcal{I}_i^{\text{unc}}$ with the sampled keyframes $\mathcal{V}_i$.
The agent analyzes temporal intervals with high uncertainty and contrasts them against other segments to deduce the underlying causes of these weaknesses, such as visual occlusions near vehicles or ambiguous body postures.
Next, to improve video generation quality and prevent transient foreground objects (e.g., passing pedestrians or vehicles) from interfering with newly synthesized activities or causing motion artifacts, the agent processes the keyframes.
It selects a representative keyframe $v_i^{\text{key}} \in \mathcal{V}_i$ and optionally invokes the editing tool $\mathcal{G}_{\text{img}}$ to remove dynamic foreground entities, recovering a clean background $I_i^{\text{bg}}$.

\suppressfloats[t]
\begin{table}[t]
\centering
\footnotesize
\setlength{\tabcolsep}{3pt}
\caption{\textbf{Performance comparison under the cross-domain paradigm.} We report AUC (\%) $\uparrow$ on MSAD, UBNormal, and ShanghaiTech. {\setlength{\fboxsep}{0pt}\colorbox{gray!15}{\hspace{2pt}Gray rows\hspace{2pt}}} denote in-domain weakly-supervised results. Results marked with $*$ and $\dagger$ are from~\cite{sun2023lstc} and~\cite{zhu2024msad}, respectively.}
\label{tab:cross_domain}
\begin{tabularx}{\columnwidth}{@{}l*{3}{>{\raggedleft\arraybackslash}X}@{}}
\toprule
Method & \multicolumn{1}{c}{MSAD} & \multicolumn{1}{c}{UBNormal} & \multicolumn{1}{c@{}}{ShanghaiTech} \\
\midrule
\rowcolor{gray!15}
MIL~\cite{sultani2018ucfcrime} & -- & $50.30^{*}$ & $86.30^{*}$ \\
\rowcolor{gray!15}
MIST~\cite{feng2021mist} & -- & $68.21^{*}$ & $94.83^{*}$ \\
\rowcolor{gray!15}
LSTC~\cite{sun2023lstc} & -- & $77.51^{*}$ & $97.79^{*}$ \\
\rowcolor{gray!15}
RTFM~\cite{tian2021rtfm} & $86.65^{\dagger}$ & $69.41^{*}$ & $97.21^{*}$ \\
\rowcolor{gray!15}
TEVAD & $86.82^{\dagger}$ & -- & -- \\
\midrule
VadCLIP & 87.70 & 53.72 & 56.68 \\
\quad + TENT & {\tiny\textcolor{ForestGreen}{$-0.00$}}\;87.70 & {\tiny\textcolor{ForestGreen}{$+0.30$}}\;54.02 & {\tiny\textcolor{ForestGreen}{$+0.00$}}\;56.68 \\
\quad + ViTTA & {\tiny\textcolor{ForestGreen}{$+0.46$}}\;88.16 & {\tiny\textcolor{ForestGreen}{$+0.54$}}\;54.26 & {\tiny\textcolor{ForestGreen}{$+0.81$}}\;57.49 \\
\quad + \textbf{EvoVAD} & {\tiny\textcolor{ForestGreen}{$+2.35$}}\;\textbf{90.05} & {\tiny\textcolor{ForestGreen}{$+6.60$}}\;\textbf{60.32} & {\tiny\textcolor{ForestGreen}{$+5.87$}}\;\textbf{62.55} \\
LaGoVAD & 89.99 & 58.07 & 38.74 \\
\quad + TENT & {\tiny\textcolor{ForestGreen}{$+0.03$}}\;90.02 & {\tiny\textcolor{ForestGreen}{$-0.12$}}\;57.95 & {\tiny\textcolor{ForestGreen}{$+1.74$}}\;40.48 \\
\quad + ViTTA & {\tiny\textcolor{ForestGreen}{$+0.00$}}\;90.00 & {\tiny\textcolor{ForestGreen}{$+0.20$}}\;58.27 & {\tiny\textcolor{ForestGreen}{$-2.75$}}\;35.99 \\
\quad + \textbf{EvoVAD} & {\tiny\textcolor{ForestGreen}{$+1.72$}}\;\textbf{91.71} & {\tiny\textcolor{ForestGreen}{$+3.60$}}\;\textbf{61.67} & {\tiny\textcolor{ForestGreen}{$+23.51$}}\;\textbf{62.25} \\
DSANet & 89.25 & 55.86 & 62.36 \\
\quad + TENT & {\tiny\textcolor{ForestGreen}{$+0.04$}}\;89.29 & {\tiny\textcolor{ForestGreen}{$+0.25$}}\;56.11 & {\tiny\textcolor{ForestGreen}{$+1.22$}}\;63.58 \\
\quad + ViTTA & {\tiny\textcolor{ForestGreen}{$-0.01$}}\;89.24 & {\tiny\textcolor{ForestGreen}{$-0.13$}}\;55.73 & {\tiny\textcolor{ForestGreen}{$+3.32$}}\;65.68 \\
\quad + \textbf{EvoVAD} & {\tiny\textcolor{ForestGreen}{$+3.84$}}\;\textbf{93.08} & {\tiny\textcolor{ForestGreen}{$+4.24$}}\;\textbf{60.10} & {\tiny\textcolor{ForestGreen}{$+22.21$}}\;\textbf{84.57} \\
\bottomrule
\end{tabularx}
\end{table}

\begin{table}[t]
\centering
\footnotesize
\setlength{\tabcolsep}{1pt}
\caption{\textbf{Performance comparison under the open-vocabulary paradigm.} We report AUC (\%) $\uparrow$ and HM (\%) $\uparrow$ on UCF-Crime following~\cite{wu2024ovvad}. Results marked with $\dagger$ are from~\cite{xu2025plovad}. HM is the harmonic mean of Base and Novel AUC.}
\label{tab:open_vocabulary}
\begin{tabular*}{\columnwidth}{@{}l@{\extracolsep{\fill}}rrrr@{}}
\toprule
Method & \multicolumn{1}{c}{All} & \multicolumn{1}{c}{Base} & \multicolumn{1}{c}{Novel} & \multicolumn{1}{c@{}}{HM} \\
\midrule
CLIP$^{\dagger}$ & 52.80 & 53.58 & 53.19 & 53.38 \\
RTFM~\cite{tian2021rtfm}$^{\dagger}$ & 84.70 & 93.78 & 85.07 & 89.21 \\
UR-DMU~\cite{zhou2023urdmu}$^{\dagger}$ & 84.81 & 94.13 & 84.57 & 89.09 \\
OVVAD~\cite{wu2024ovvad}$^{\dagger}$ & 86.40 & 93.80 & 88.20 & 90.91 \\
PLOVAD~\cite{xu2025plovad}$^{\dagger}$ & 86.78 & 94.90 & 87.75 & 91.19 \\
\midrule
PLOVAD~\cite{xu2025plovad} & 85.95 & 94.29 & 87.24 & 90.63 \\
\quad + TENT & {\tiny\textcolor{ForestGreen}{$-0.02$}}\,85.93 & {\tiny\textcolor{ForestGreen}{$+0.02$}}\,94.31 & {\tiny\textcolor{ForestGreen}{$-0.08$}}\,87.16 & {\tiny\textcolor{ForestGreen}{$-0.04$}}\,90.59 \\
\quad + ViTTA & {\tiny\textcolor{ForestGreen}{$+0.04$}}\,85.99 & {\tiny\textcolor{ForestGreen}{$+0.06$}}\,94.35 & {\tiny\textcolor{ForestGreen}{$+0.11$}}\,87.35 & {\tiny\textcolor{ForestGreen}{$+0.09$}}\,90.72 \\
\quad + \textbf{EvoVAD} & {\tiny\textcolor{ForestGreen}{$+1.44$}}\,\textbf{87.39} & {\tiny\textcolor{ForestGreen}{$+0.89$}}\,\textbf{95.18} & {\tiny\textcolor{ForestGreen}{$+1.02$}}\,\textbf{88.26} & {\tiny\textcolor{ForestGreen}{$+0.96$}}\,\textbf{91.59} \\
\bottomrule
\end{tabular*}
\end{table}

\begin{table}[t]
\centering
\footnotesize
\setlength{\tabcolsep}{1pt}
\caption{\textbf{Performance under the open-world paradigm.} AUC (\%) $\uparrow$ and AP (\%) $\uparrow$ on MSAD under Drift@5. Avg. is the arithmetic mean over five sets. Results marked with $\dagger$ are from~\cite{liu2026lagovad}.}
\label{tab:open_world_per_set}
\begin{tabular*}{\columnwidth}{@{}l@{\hspace{2pt}\extracolsep{0pt}}c@{\extracolsep{\fill}}*{4}{c}r@{}}
\toprule
Method & Set 1 & Set 2 & Set 3 & Set 4 & Set 5 & \multicolumn{1}{c@{}}{Avg.} \\
\midrule
\multicolumn{7}{@{}l}{\textbf{\textit{AUC (\%)}} $\uparrow$} \\
HolmesVAU~\cite{zhang2025holmesvau}$^{\dagger}$ & - & - & - & - & - & 84.30 \\
LAVAD~\cite{zanella2024lavad}$^{\dagger}$ & - & - & - & - & - & 72.20 \\
LaGoVAD & 86.82 & 84.89 & 83.27 & 86.86 & 84.43 & 85.25 \\
\quad + TENT & \textbf{86.88} & 84.84 & 83.22 & 86.92 & 84.45 & {\tiny\textcolor{ForestGreen}{$+0.01$}}\,85.26 \\
\quad + ViTTA & 86.82 & 84.90 & 83.27 & 86.86 & 84.43 & {\tiny\textcolor{ForestGreen}{$+0.00$}}\,85.26 \\
\quad + \textbf{EvoVAD} & 86.84 & \textbf{87.64} & \textbf{85.62} & \textbf{87.22} & \textbf{87.55} & {\tiny\textcolor{ForestGreen}{$+1.72$}}\,\textbf{86.97} \\
\midrule
\multicolumn{7}{@{}l}{\textbf{\textit{AP (\%)}} $\uparrow$} \\
HolmesVAU~\cite{zhang2025holmesvau}$^{\dagger}$ & - & - & - & - & - & 34.30 \\
LAVAD~\cite{zanella2024lavad}$^{\dagger}$ & - & - & - & - & - & 31.50 \\
LaGoVAD & 39.23 & 35.87 & 30.52 & 46.84 & 34.33 & 37.36 \\
\quad + TENT & \textbf{39.37} & 35.69 & 30.42 & \textbf{47.00} & 34.33 & {\tiny\textcolor{ForestGreen}{$+0.00$}}\,37.36 \\
\quad + ViTTA & 39.23 & 35.88 & 30.52 & 46.84 & 34.33 & {\tiny\textcolor{ForestGreen}{$+0.00$}}\,37.36 \\
\quad + \textbf{EvoVAD} & 35.28 & \textbf{47.13} & \textbf{36.55} & 42.05 & \textbf{39.38} & {\tiny\textcolor{ForestGreen}{$+2.72$}}\,\textbf{40.08} \\
\bottomrule
\end{tabular*}
\end{table}

Guided by the diagnosed weaknesses and the generation budget $B$, the agent then formulates a scene-tailored synthesis plan comprising contrasting prompt pairs: normal activity prompts describing regular activities in the scene (e.g., pedestrians walking past parked cars) and diverse anomalous activity prompts for the same scene (e.g., a pedestrian falling or a vehicle collision).
Finally, using $I_i^{\text{bg}}$ as the initial reference frame and each planned prompt $p$ as dynamic guidance, the agent invokes the video generation tool $\mathcal{G}_{\text{vid}}$ to synthesize the videos.
Because the synthesized activities are dictated by the prompts, each video is paired with an accurate video-level label $y^{\text{syn}}$, a textual description, and temporal annotations of anomalous intervals with minor noise. These data can be used to construct training sets for weakly supervised, fully supervised, and text-based learning.
This design is compatible with agents built on different LLMs, with ablations in the supplementary materials.

\subsection{Model Update}
\label{subsec:update}

Before adapting the detector, we aggregate the synthesized datasets across all selected uncertain deployment scenes to assemble the evolutionary dataset $z_{k+1}$ for round $k$:
\begin{equation}
\label{eq:dataset_assembly}
z_{k+1} = \mathcal{D}_{\text{syn}}^{(k)} = \bigcup_{x_i \in \mathcal{X}_k^{\text{unc}}} \mathcal{D}_i^{\text{syn}}.
\end{equation}
With this scene-tailored adaptation dataset $\mathcal{D}_{\text{syn}}^{(k)}$, the detector $f_k$ is adapted using its original training objective $\mathcal{L}_{\text{orig}}$ to ensure architectural compatibility across diverse detectors.
Specifically,
\begin{equation}
\label{eq:parameter_update}
f_{k+1} = \operatorname*{arg\,min}_{f} \mathbb{E}_{(\tilde{x}, y^{\text{syn}}) \sim \mathcal{D}_{\text{syn}}^{(k)}} \mathcal{L}_{\text{orig}}\big(f(\tilde{x}),\, y^{\text{syn}}\big),
\end{equation}
where $\mathcal{L}_{\text{orig}}$ is the original loss function used during offline training (e.g., ranking loss in multiple instance learning), and the update can be realized by, e.g., full fine-tuning or parameter-efficient fine-tuning.
The updated detector $f_{k+1}$ is then used as the input to the next recursive round.

Details on perturbation parameters, agentic synthesis, fine-tuning schemes, and prompts are provided in Sections~B and~F of the supplementary material.

\section{Experiments}
\label{sec:experiments}

\begin{figure*}[t]
  \centering
\begin{minipage}[t]{0.32\textwidth}
  \vspace{0pt}
  \centering
  \captionsetup{skip=2pt}
  \includegraphics[width=\linewidth]{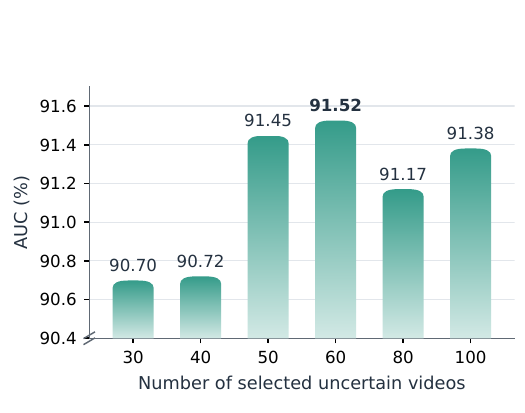}
  \caption{\textbf{Performance comparison across different numbers of selected uncertain videos.}
  Peak AUC on MSAD under the cross-domain protocol, with 60 optimization steps per round.}
  \label{fig:msad_topn_best_auc}
\end{minipage}\hfill
\begin{minipage}[t]{0.32\textwidth}
  \vspace{0pt}
  \centering
  \captionsetup{skip=2pt}
  \includegraphics[width=\linewidth]{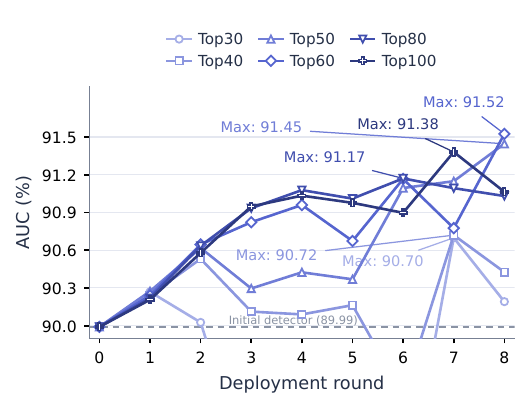}
  \caption{\textbf{Evolving trajectory across different numbers of selected uncertain videos.}
  Round-wise AUC on MSAD under the cross-domain protocol, with 60 optimization steps per round.}
  \label{fig:msad_round_auc_60steps}
\end{minipage}\hfill
\begin{minipage}[t]{0.32\textwidth}
  \vspace{0pt}
  \centering
  \captionsetup{skip=2pt}
  \includegraphics[width=\linewidth]{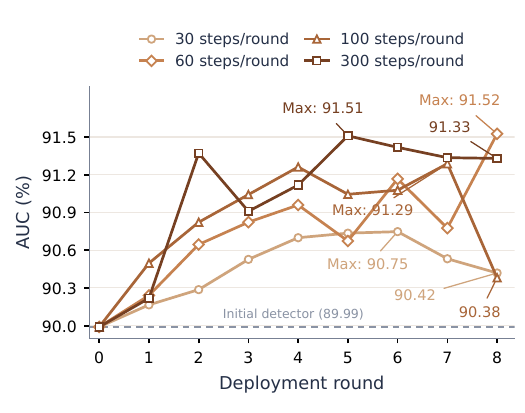}
  \caption{\textbf{Evolving trajectory across different numbers of optimization steps.}
  Round-wise AUC on MSAD under the cross-domain protocol, with Top60 selection.}
  \label{fig:msad_top60_steps}
\end{minipage}
\end{figure*}

\subsection{Experimental Setup}
\label{subsec:exp_setup}

\paragraph{Evaluation protocols.}
We evaluate EvoVAD under three complementary protocols that jointly probe domain shift, category shift, and concept drift during deployment.
(i)~\textit{Cross-domain.}
Each detector is trained on its source training set and deployed on three unseen benchmarks, MSAD~\cite{zhu2024msad}, UBNormal~\cite{acsintoae2022ubnormal}, and ShanghaiTech~\cite{zhong2019graph}. We report frame-level AUC (\%).
(ii)~\textit{Open-vocabulary.}
Following~\cite{wu2024ovvad}, six anomaly classes on UCF-Crime~\cite{sultani2018ucfcrime} are used for training, while seven anomaly classes are held out and appear only during deployment. We report AUC on all, base, and novel classes, together with their harmonic mean (HM).
(iii)~\textit{Open-world.}
We adopt the Drift@5 protocol~\cite{liu2026lagovad} on MSAD, where five different subsets of anomaly categories define abnormal behavior in turn. We report the average AUC and AP over the five definitions.

\paragraph{Baselines.}
To validate generality, we instantiate EvoVAD on four VAD models: VadCLIP~\cite{wu2024vadclip}, DSANet~\cite{yin2026dsanet}, and LaGoVAD~\cite{liu2026lagovad} for cross-domain VAD, and PLOVAD~\cite{xu2025plovad} for open-vocabulary VAD, with LaGoVAD evaluated under open-world VAD. Each detector keeps its original training objective and architecture, except for optional parameter-efficient fine-tuning modules. Unless otherwise stated, we report results from our own reproductions.

\paragraph{Deployment adaptation baselines.}
We further compare with TENT~\cite{wang2021tent} and ViTTA~\cite{lin2023vitta}, two general adaptation methods that work on unlabeled videos during deployment. TENT optimizes LayerNorm affine parameters via prediction-entropy minimization, whereas ViTTA aligns feature statistics to source statistics.

\paragraph{Implementation.}
The number of perturbed variants $M=10$, the number of uniformly sampled keyframes $L=32$, and the seed are fixed in all experiments, and model updates use a fixed batch size of 64. We use a simple gated residual adapter \cite{houlsby2019adapter} for model updates to mitigate catastrophic forgetting. Unless otherwise stated, the reported best results use Top-60 uncertain videos per round, synthesize two videos per source video, and run for 23 recursive rounds with 300 update steps per round; video generation is performed by a locally deployed MiniMax-H3~\cite{minimax2026h3} model in bf16 precision, producing 15-second 480p clips with an 8-step LoRA~\cite{hu2022lora} for acceleration. Learning rates, weight decay, loss weights, and other optimization hyperparameters follow the official configuration of each method.

More details on the environment and the implementation of baselines are provided in Sec.~C of the supplementary.

\subsection{Quantitative Comparison}
\label{subsec:quantitative_results}

Across the three evaluation paradigms, EvoVAD improves baseline detectors by an average of 3.8 points (+8.2, +1.1, and +2.2 on cross-domain, open-vocabulary, and open-world settings, respectively), substantially outperforming other general deployment adaptation methods (+0.1 points on average).
In the cross-domain setting (Table~\ref{tab:cross_domain}), on MSAD whose distribution is closer to the training source, EvoVAD further boosts strong baselines by an average of 2.64\% and even surpasses existing in-domain weakly-supervised methods. Meanwhile, although UBNormal and ShanghaiTech lie farther from the source distribution and thus suffer from low initial performance, EvoVAD achieves substantial average gains of 4.81\% and 17.20\% on these two benchmarks, respectively, approaching or even outperforming several in-domain counterparts.
Under the open-vocabulary setting (Table~\ref{tab:open_vocabulary}), EvoVAD yields a larger gain on novel classes than on base classes, proving that our data-centric evolution effectively adapts to unseen anomalies during deployment and holds the potential to dynamically adjust synthesized categories according to newly observed anomalies.
Under the open-world Drift@5 protocol (Table~\ref{tab:open_world_per_set}), EvoVAD increases average AUC by 1.72 points and AP by 2.72 points over stagnant baselines, demonstrating that even without specialized modifications for dynamic category shifts, our method sharpens temporal localization to significantly boost overall performance.

\begin{table}[t]
\centering
\scriptsize
\setlength{\tabcolsep}{3pt}
\caption{\textbf{Component ablation of LaGoVAD on MSAD under the cross-domain and Drift@5 protocols.}}
\label{tab:component_ablation}
\begin{tabular}{@{}ccccccc@{}}
\toprule
\# & \begin{tabular}[c]{@{}c@{}}Synthetic\\Videos\end{tabular} & \begin{tabular}[c]{@{}c@{}}Self-\\Diagnosis\end{tabular} & \begin{tabular}[c]{@{}c@{}}Agentic Data\\Evolution\end{tabular} & \begin{tabular}[c]{@{}c@{}}Recursive\end{tabular} & \multicolumn{1}{c}{\begin{tabular}[c]{@{}c@{}}Cross-domain\\AUC (\%) $\uparrow$\end{tabular}} & \multicolumn{1}{c@{}}{\begin{tabular}[c]{@{}c@{}}Drift@5\\AUC (\%) $\uparrow$\end{tabular}} \\
\midrule
1 & $\times$ & $\times$ & $\times$ & $\times$ & 89.99 & 85.25 \\
2 & $\checkmark$ & $\times$ & $\times$ & $\times$ & 90.07 & 85.31 \\
\midrule
3 & $\checkmark$ & $\checkmark$ & $\times$ & $\times$ & 90.29 & 85.40 \\
4 & $\checkmark$ & $\times$ & $\checkmark$ & $\times$ & 90.88 & 86.11 \\
5 & $\checkmark$ & $\checkmark$ & $\checkmark$ & $\times$ & 91.05 & 86.41 \\
\midrule
6 & $\checkmark$ & $\checkmark$ & $\times$ & $\checkmark$ & 90.76 & 85.43 \\
7 & $\checkmark$ & $\times$ & $\checkmark$ & $\checkmark$ & 91.34 & 86.67 \\
8 & $\checkmark$ & $\checkmark$ & $\checkmark$ & $\checkmark$ & \textbf{91.71} & \textbf{86.97} \\
\bottomrule
\end{tabular}
\end{table}

\subsection{Ablation Studies}
\label{subsec:ablation_studies}

We first evaluate the contribution of each component, followed by a comprehensive exploration of key hyperparameters. Unless otherwise specified, ablation experiments are conducted using LaGoVAD on MSAD.

\suppressfloats[t]
\begin{figure}[t]
  \centering
  \captionsetup{skip=2pt}
  \includegraphics[width=\columnwidth]{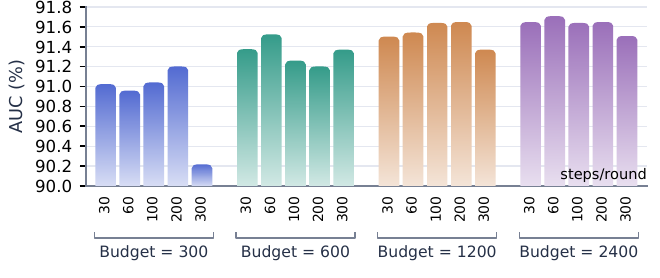}
  \caption{Performance with different update steps per round under fixed total update budgets.}
  \label{fig:fixed_step_budget}
  \vspace{-6pt}
\end{figure}

\begin{figure}[t]
  \centering
  \captionsetup{skip=2pt}
  \includegraphics[width=\columnwidth]{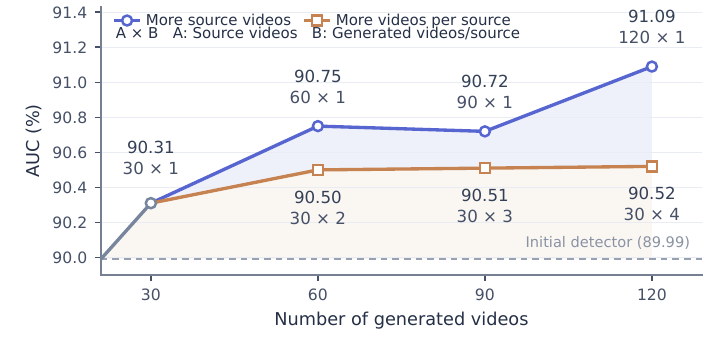}
  \caption{Scaling source videos versus videos per source.}
  \label{fig:generation_scaling_auc}
  \vspace{-8pt}
\end{figure}

\paragraph{Component ablation.}
To validate each core component in EvoVAD, we conduct progressive ablation experiments on LaGoVAD under cross-domain and Drift@5 protocols (Table~\ref{tab:component_ablation}). Unguided synthetic videos (row 2) yield negligible improvement, showing that random generation fails to address perceptual bottlenecks. Conversely, self-diagnosis and agentic data evolution individually deliver consistent gains, with their combination (row 5) performing better. Finally, integrating these with recursive deployment (rows 6--8) yields the best results, confirming that recursive self-improvement and targeted data evolution are complementary and indispensable for robust detection.

\paragraph{How to balance uncertainty selection ratio, per-round update steps, and evolution rounds?}
Interestingly, from the perspective of recursive self-improvement, the number of selected uncertain videos, per-round optimization steps, and evolution rounds behave much like the batch size, learning rate, and training steps in machine learning (Figures~\ref{fig:msad_topn_best_auc}--\ref{fig:msad_top60_steps}). Much like increasing the batch size, selecting more uncertain videos yields noticeably steadier improvement across rounds (Figure~\ref{fig:msad_round_auc_60steps}). Similarly, akin to a larger learning rate, increasing per-round optimization steps from 60 to 120--300 triggers more severe inter-round oscillations (Figure~\ref{fig:msad_top60_steps}).
Moreover, we observe that evolving for too many rounds eventually leads to overfitting, as the trajectories exhibit an inverted-U trend across rounds.
Finally, Figure~\ref{fig:fixed_step_budget} shows that increasing the total optimization budget generally improves performance, though the marginal gains diminish.
We find that the optimal per-round steps lie in the 60--200 range, and larger total budgets favor smaller per-round updates, which is consistent with the practice of using lower learning rates for extended training. Empirically, we find it reasonable to set the per-round optimization steps to roughly 1.5--3 epochs over the evolved data (including 10-crop augmentations).

\suppressfloats[t]
\begin{figure}[t]
  \centering
  \includegraphics[width=\columnwidth]{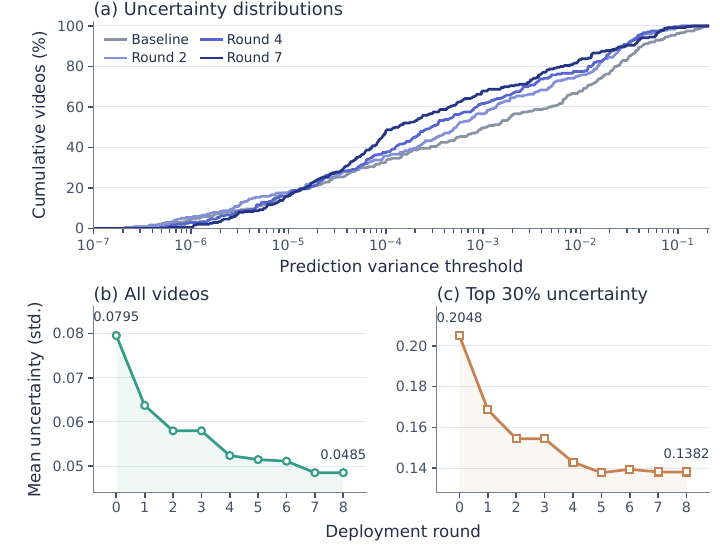}
  \caption{\textbf{Changes of uncertainty during self-improvement.} (a) Cumulative distributions of uncertainty across rounds. (b, c) Average uncertainty across all videos and the top 30\% most uncertain videos, respectively.}
  \label{fig:uncertainty_analysis}
  \label{fig:cumulative_uncertainty_distribution}
  \label{fig:mean_uncertainty_rounds}
  \vspace{-8pt}
\end{figure}

\paragraph{Scaling scene diversity or activity diversity?}
We further examine how scaling the number of source scenes versus synthesized videos per scene affects adaptation (Figure~\ref{fig:generation_scaling_auc}). Generating more than one normal--anomalous pair per scene yields only marginal gains, whereas expanding scene coverage (scene diversity) yields more persistent gains than synthesizing more videos per scene (activity diversity). This confirms that covering diverse deployment scenes outweighs exhaustive per-scene generation.

\paragraph{How does prediction uncertainty evolve across rounds?}
To verify whether recursive self-improvement resolves model ambiguity, we track the evolution of prediction uncertainty during deployment. As rounds progress, the cumulative distribution shifts toward lower uncertainty values (Figure~\ref{fig:uncertainty_analysis}a). Consistently, average uncertainty decreases steadily across both the entire benchmark (Figure~\ref{fig:uncertainty_analysis}b) and the top 30\% most uncertain videos (Figure~\ref{fig:uncertainty_analysis}c), confirming that targeted data evolution effectively mitigates perceptual bottlenecks and strengthens prediction confidence.

Additional ablations, including model updating methods and generative models, are detailed in Sec.~D of the supplementary. We also provide qualitative visualizations in Sec.~E of the supplementary.

\section{Conclusion}

In this paper, we presented EvoVAD, a data-centric recursive self-improvement framework for video anomaly detection during deployment.
By coupling model-agnostic uncertainty estimation and self-diagnosis with agentic video evolution, EvoVAD enables detectors to autonomously identify weaknesses in deployment scenes and adapt recursively without human intervention.
Extensive evaluations across different protocols and detector architectures demonstrate the strong generalizability of our approach.
In the future, we plan to further optimize in-deployment computational efficiency and investigate autonomous continual adaptation in continuous streaming environments.

\end{document}